\documentclass[]{article}
\usepackage{amssymb}
\usepackage{amsmath}
\usepackage{graphicx}
\usepackage{subfigure}
\usepackage{makeidx}
\usepackage{multicol}
\usepackage[export]{adjustbox}
\usepackage[justification=centering]{caption}
\usepackage{chngcntr}
\counterwithout{figure}{section}
\usepackage{float}

\usepackage{fancyhdr}
\usepackage{booktabs}
\let\origtitle\title 
\renewcommand{\title}[1]{\lfoot{\textit{#1}}\origtitle{\textbf{#1}}}
\renewcommand{\sectionmark}[1]{\markboth {}{}}

\date{}

\newcounter{lemma}

\newcounter{theorem}

\usepackage{tikz}
\usepackage{flafter}
\usetikzlibrary{positioning,arrows.meta,fit}
\usepackage{cite}
\usepackage[hidelinks]{hyperref}
\newcommand{\ours}{HeadPoseFormer}
\newcommand{\HeadFormerTitle}{HeadPoseFormer: A Compact Motion-Token Transformer for Low-Latency Head-Pose Prediction on XR~Edge~Devices}
\title{\HeadFormerTitle}
\hypersetup{pdfauthor={Chaitanya Peshin, Upendra Yanamandra Seetharaman, Aakash Namboodiri, Devansh Jain},pdftitle={HeadPoseFormer: A Compact Motion-Token Transformer for Low-Latency Head-Pose Prediction on XR Edge Devices}}
\begin{document}
\maketitle
\thispagestyle{fancy}
{\centering
\author{Chaitanya Peshin\footnote{cpeshin@andrew.cmu.edu}$^{,*}$, Upendra Yanamandra Seetharaman\footnote{uyanaman@andrew.cmu.edu}$^{,*}$, Aakash~Namboodiri\footnote{anambood@andrew.cmu.edu}, Devansh~Jain\footnote{djain2@andrew.cmu.edu}}\\
\thanks{Carnegie Mellon University, Pittsburgh, PA, USA}\par}
{\renewcommand{\thefootnote}{*}\footnotetext{These authors contributed equally to this work.}}
\setlength{\emergencystretch}{1.5em}
\setlength{\textfloatsep}{12pt plus 2pt minus 3pt}
\setlength{\intextsep}{9pt plus 2pt minus 2pt}
\setlength{\floatsep}{9pt plus 2pt minus 2pt}
\lfoot{\resizebox{\linewidth}{!}{\textit{\HeadFormerTitle}}}
\begin{abstract}
Extended-reality (XR) headsets must predict head orientation to hide motion-to-photon latency. We present HeadPoseFormer, a compact transformer that predicts orientation 200\,ms ahead for unseen users in the 9th Activity and Behavior Computing (ABC) Challenge. The challenge gives up to 400 past quaternions at 100\,Hz, and HeadPoseFormer uses only the latest 100 (1\,s). We propose motion features comprising head-frame angular velocity and tilt, which do not depend on the user's facing direction (yaw). In the 200-sample variant, these features reduce error by 11.1\% compared with raw quaternions. A convolution block then groups the features into 19 tokens of 50\,ms each, which a transformer encodes. Rather than predicting future poses directly, the decoder extrapolates the current angular velocity with learned per-step gains and predicts only a residual correction. With 121,892 parameters, HeadPoseFormer reaches $4.52^\circ$ error at 200\,ms on 1,330 BOXRR-23 test users, 19.1\% below tuned damped velocity. On the organisers' hidden test data, it scored $4.65^\circ$ at 1.2\,ms per window on a Qualcomm neural processing unit (NPU), ranking second overall and joint first for innovation.
\end{abstract}

\section{Introduction}
\label{sec:intro}
XR headsets render each frame for a head pose measured shortly before display. To hide this motion-to-photon delay, they render for a predicted pose instead~\cite{azuma1995,lavalle2014}. Edge rendering adds network delay, which pushes the prediction horizon further out~\cite{zhong2025,zhong2026calibration}. In the 9th ABC Challenge, a model receives up to 400 past quaternions from an unseen user and must predict the next 20 orientations (200\,ms at 100\,Hz). Entries are scored on accuracy (40\%), latency (30\%), parameter count (10\%) and innovation (20\%). Accuracy is the mean geodesic error of the final predicted sample,
\begin{equation}
\theta=2\arccos\bigl|\langle\hat q_{t+20},q_{t+20}\rangle\bigr|.
\label{eq:metric}
\end{equation}

Over 200\,ms, heads start, stop and reverse. Constant-velocity extrapolation therefore lags behind new turns and overshoots turns that are ending. On held-out users it is even worse than assuming the head stays still ($7.48^\circ$ against $6.62^\circ$). 

Following the challenge scoring, we set four goals for our solution:
\begin{enumerate}\setlength{\itemsep}{1pt}\setlength{\parskip}{0pt}
\item Accuracy: beat tuned damped velocity, the strongest classical baseline, at 200\,ms for users unseen in training, since accuracy carries 40\% of the score.
\item Efficiency: stay under 150k parameters and a few million multiply--accumulate operations (MACs) per forecast, since latency and size carry another 40\%.
\item Deployability: export one stateless Open Neural Network Exchange (ONNX) graph without fused attention kernels or unrolled recurrence, as the artifact guidelines advise~\cite{abc_artifacts}.
\item Invariance: make predictions independent of the user's facing direction (yaw), since users in the data face arbitrary directions.
\end{enumerate}
HeadPoseFormer addresses these goals with three design choices. First, it reads head-frame angular velocity and tilt instead of raw quaternions, which carry an arbitrary heading and are discontinuous for learning~\cite{zhou2019}. Second, it compresses one second of history into 20 tokens. Third, it predicts residual corrections to a learned velocity prior, since predicting change from the last pose helps motion forecasters~\cite{martinez2017}.

This work makes two contributions. We present HeadPoseFormer, a single stateless ONNX graph with 122k parameters. On 1,330 unseen users it reaches $4.52^\circ$, 19.1\% below tuned damped velocity, and runs in 0.246\,ms per forecast on a desktop central processing unit (CPU). In the official evaluation it scored $4.65^\circ$ at 1.2\,ms on a Qualcomm NPU and placed second overall. We also benchmark 13 predictors, including orientation-only adaptations of KalmanNet~\cite{revach2022}, QuaterNet~\cite{pavllo2018,pavllo2019extended}, MOUNT~\cite{chen2024mount} and controlled residual learning~\cite{yoon2022}. All of them are scored through exported graphs on the same user-disjoint windows. The code, trained model and result tables~\cite{hpfcode}, and a project page that runs HeadPoseFormer in the browser~\cite{hpfpage}, are publicly available.

\section{Related Work}
Filter-based headsets extrapolate the current angular velocity~\cite{lavalle2014}, and the error of this extrapolation grows quickly with the horizon~\cite{azuma1995}. Kalman filters on quaternions and the rotation manifold~\cite{himberg2013,sola2017,zhong2025} smooth this estimate, but they rely on fixed motion models such as constant velocity or acceleration. Real heads start, stop and reverse within 200\,ms, which breaks these models. KalmanNet learns the filter gain~\cite{revach2022} but keeps the same model structure.

Learned motion predictors replace these fixed models with trained networks. Six-degree-of-freedom (6DoF) predictors for augmented reality (AR) and edge XR use controlled residuals~\cite{yoon2022}, uncertainty estimates~\cite{chen2024mount} or calibration-robust multi-horizon training~\cite{zhong2026calibration}. They target full 6DoF pose with different inputs and horizons, so their results are hard to compare. QuaterNet~\cite{pavllo2018,pavllo2019extended} feeds world-frame quaternions to a recurrent network. Such inputs are tied to the direction the user faces and are discontinuous for learning~\cite{zhou2019}. HeadPoseFormer instead uses head-frame motion features, which do not change with the user's facing direction.

Patch transformers shorten their inputs by embedding short segments as single tokens~\cite{dosovitskiy2021}. PatchTST~\cite{nie2023patch} patches each channel separately, which suits independent sensor channels. The three angular-velocity components are coupled by rotation, so HeadPoseFormer embeds all ten feature channels of a patch together. GRT shows that transformer accuracy keeps improving with more data~\cite{huang2025grt}, which motivated our large-transformer experiment.

\section{Data}
\label{sec:data}
This study uses the Berkeley Open Extended Reality Recordings 2023 (BOXRR-23) dataset~\cite{nair2024boxrr} provided by the challenge, filtered with the challenge's rules. We resample each session to 100\,Hz with spherical linear interpolation (SLERP) and hemisphere-align consecutive quaternions.

A stable user-identifier hash assigns 10{,}677 training, 1{,}357 validation and 1{,}330 test users, with no user overlap. Validation selects checkpoints and test users are excluded from fitting. Training samples at most 300 chunks per user with random crops. Validation and test use up to 40 nonoverlapping 420-sample windows per user, giving 46{,}474 test windows. All models are scored on the same windows, which controls comparison variance~\cite{pavllo2019extended}.

\section{Method}
\label{sec:method}

\begin{figure}[!htb]
\centering
\includegraphics[width=\linewidth]{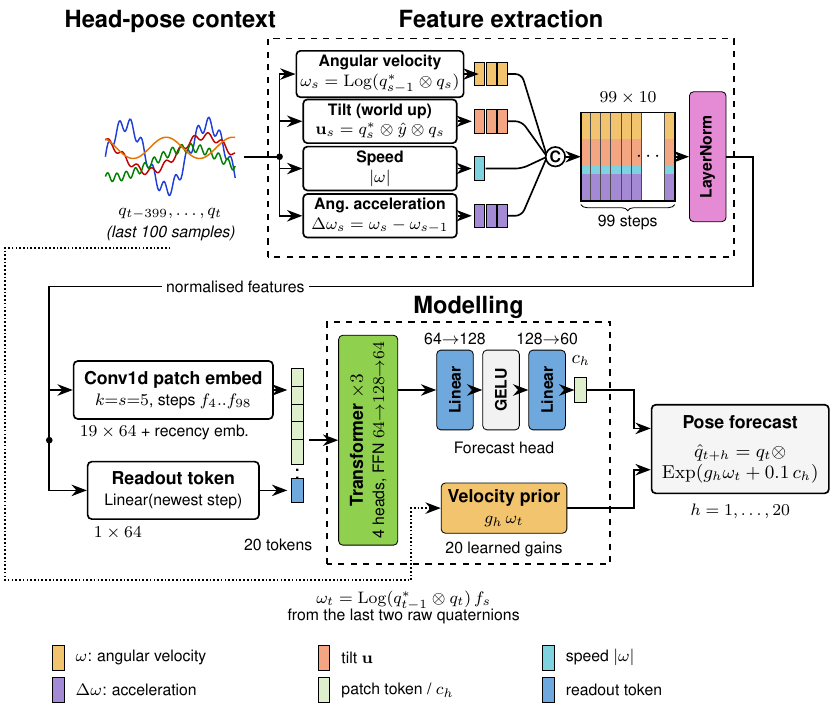}
\caption{HeadPoseFormer architecture.}
\label{fig:arch}
\end{figure}

In Figure~\ref{fig:arch}, $q^*$ denotes quaternion conjugation and $\hat y=(0,0,1,0)$ is world up. For consecutive unit quaternions, we form $\Delta q_t=q_{t-1}^{-1}\otimes q_t=(\Delta w_t,\Delta\mathbf v_t)$ and approximate head-frame angular velocity by
\begin{equation}
\omega_t\approx 2\Delta w_t\Delta\mathbf v_t f_s,\qquad f_s=100\,\mathrm{Hz}.
\end{equation}
Changing either input quaternion's sign negates both relative components, so their product is unchanged. For relative angle $\phi$ and axis $\mathbf a$, $2\Delta w_t\Delta\mathbf v_t=\sin(\phi)\mathbf a\approx\phi\mathbf a$. Tilt is the world-up vector seen from the head, $u_t=\mathrm{vec}(q_t^{-1}\otimes(0,0,1,0)\otimes q_t)$. Together with speed and angular-acceleration features, this gives ten channels. Velocity is scaled by $1/3$, speed uses that scaled velocity, and consecutive scaled-velocity differences are multiplied by 10. These factors bring all channels to roughly the unit range of the tilt vector.

For a fixed world-heading rotation $r$, $q'_t=r\otimes q_t$ satisfies
\begin{equation}
(q'_{t-1})^{-1}\otimes q'_t=q_{t-1}^{-1}\otimes q_t.
\label{eq:invariance}
\end{equation}
Tilt is likewise invariant when $r$ preserves world up. Composing with $q_t$ restores world coordinates.

We use only the newest 100 orientations (1\,s), because a variant with 200 samples and one more transformer block gains just $0.043^\circ$ for 64\% more latency (Table~\ref{tab:ablation}). They yield 99 feature steps $f_0,\ldots,f_{98}$. We compute differences and per-step LayerNorm before taking
\begin{equation}
F_{\rm patch}=F[:,99-19\cdot5:]=F[:,4:99].
\label{eq:slicing}
\end{equation}
Thus the oldest four feature steps are excluded from patch input; the newest 95 form 19 nonoverlapping tokens through Conv1d with kernel and stride five. Each 50\,ms token shortens the sequence fivefold, which keeps attention cheap while staying much shorter than the 200\,ms horizon. There is no padding. The first retained acceleration feature can depend on its preceding velocity. A separate readout token uses $f_{98}$, duplicating the newest step already present in the last patch. Learned recency embeddings and three pre-norm transformer blocks~\cite{vaswani2017,xiong2020} process 20 tokens at width 64, with four heads and Gaussian error linear unit (GELU)~\cite{hendrycks2016} feed-forward layers of width 128. This size keeps the model near 120k parameters and 2.2\,M MACs, within our efficiency goal. The normalised readout drives the forecast head (Figure~\ref{fig:arch}).

We predict relative motion around a velocity prior:
\begin{equation}
\hat q_{t+h}=q_t\otimes\mathrm{Exp}(g_h\omega_t+0.1c_h),\quad h=1,\ldots,20,
\end{equation}
where $g_h$ are learned horizon-dependent gains with time units and $c_h\in\mathbb R^3$ are corrections. The forecast head is Linear($64\to128$)--GELU--Linear($128\to60$). Its final layer is zero-initialised, so the untrained model outputs exactly the velocity prior and training starts from a strong baseline. The factor 0.1 keeps early corrections small. Loss is $\mathcal L=\overline{\theta_{20}}+0.1\overline{\theta_{1..20}}$, using the stable equivalent geodesic expression $2\operatorname{atan2}(\|\mathbf v\|,|w|)$ for the relative error quaternion. The endpoint term matches the challenge metric. The auxiliary term, weighted 0.1, keeps intermediate horizons trained without competing with the scored endpoint (Section~\ref{sec:ablation}).

We use AdamW~\cite{loshchilov2019}, a one-cycle schedule~\cite{smith2019} peaking at $10^{-3}$, batch 256, gradient clipping 1.0 and up to 40{,}000 steps. Validation runs every 1{,}000 steps with patience eight; we export the best checkpoint. Training used PyTorch 2.11.0 with CUDA and seed 0; accelerator, duration and stopping step were not logged.

The stateless ONNX opset-17 graph maps $[1,400,4]$ input to $[1,20,4]$ \mbox{unit} quaternions in $(w,x,y,z)$ order, reading only the last 100 inputs. \mbox{Explicit} MatMul--Softmax attention avoids fused kernels. The graph uses a polynomial quaternion exponential and has no unrolled recurrence. On checked inputs, ONNX and PyTorch outputs differ by at most $1.19\times10^{-7}$. HeadPoseFormer uses 121{,}892 parameters and 2.202\,M MACs. Float32 parameter values occupy 0.49\,MB, excluding graph constants, activations and runtime workspace.

\section{Experiments}
\label{sec:results}
All models use the same cache and user split and are evaluated through exported ONNX graphs on the same 46{,}474 test windows. Latency is median single-call ONNX Runtime time on one CPU thread. We did not log the CPU model, so these timings support only within-machine comparisons. Paired 95\% intervals use 1{,}000 user-bootstrap resamples to account for correlated windows~\cite{efron1993}.

Baselines include last orientation, constant velocity and damped velocity ($\beta=0.9$, tuned on training users). The learned baselines are a gated recurrent unit (GRU)~\cite{cho2014}, a long short-term memory (LSTM) network~\cite{hochreiter1997}, a temporal convolutional network (TCN)~\cite{bai2018}, an S4D-Real state-space model (SSM)~\cite{gu2022s4d} and a KalmanNet~\cite{revach2022} whose state holds angular velocity and acceleration. We also adapt three motion predictors to head orientation only, namely QuaterNet~\cite{pavllo2018,pavllo2019extended}, MOUNT~\cite{chen2024mount} and controlled residual learning~\cite{yoon2022}. To test whether model size helps, we also train a large transformer, a 1.34\,M-parameter GRT-style~\cite{huang2025grt} encoder--decoder with spectral discrete Fourier transform (DFT) tokens, horizon queries, and speed and mirror augmentation. GRU-128-200 denotes the width-128 GRU with 200-sample context; HeadPoseFormer-200 denotes our variant with 200-sample context and four transformer blocks (157k parameters).

\begin{figure}[!htb]
\centering
\IfFileExists{figs/fig_tradeoff.pdf}{\includegraphics[width=0.85\columnwidth]{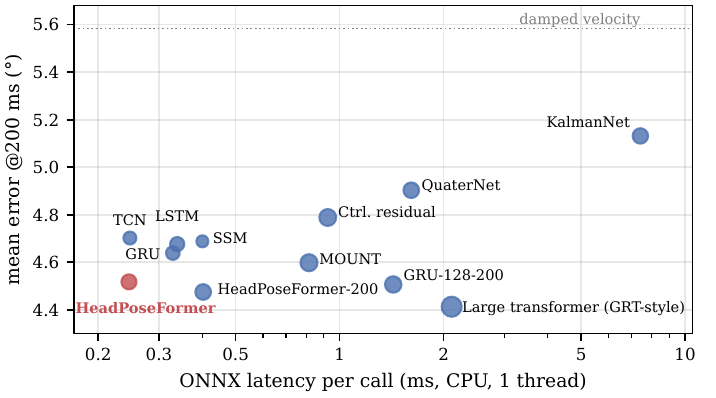}}{\fbox{fig\_tradeoff.pdf}}
\caption{Accuracy versus ONNX latency (marker area scales logarithmically with parameter count). HeadPoseFormer lies on the measured accuracy--latency frontier. The large GRT-style transformer reduces error by about $0.10^\circ$ at 35.5$\times$ the MACs.}
\label{fig:tradeoff}
\end{figure}

\begin{table}[!htb]
\caption{Test results (46{,}474 windows, 1{,}330 unseen users). Error in degrees; p95 is the 95th-percentile error at 200\,ms. Lower error, parameter count, MACs and latency are preferable. HeadPoseFormer is in bold; the last row is a model-size experiment.}
\label{tab:main}
\centering\footnotesize
\setlength{\tabcolsep}{3pt}
\begin{tabular}{lrrrrrr}
\toprule
Model & @200\,ms & @100\,ms & p95 & Params & MACs & ms \\
\midrule
Last orientation      & 6.618 & 3.777 & 16.82 & 0 & 0 & -- \\
Constant velocity     & 7.479 & 3.227 & 19.19 & 0 & 620 & -- \\
Damped velocity       & 5.584 & 2.771 & 13.95 & 2 & 680 & -- \\
\midrule
KalmanNet             & 5.131 & 2.581 & 12.74 & 140k & 13.7M & 7.42 \\
QuaterNet (adapt.)    & 4.903 & 2.463 & 12.01 & 151k & 17.7M & 1.61 \\
Ctrl.\ residual (adapt.) & 4.788 & 2.417 & 11.75 & 270k & 2.1M & 0.92 \\
TCN                   & 4.702 & 2.787 & 11.51 & 49k & 3.7M & 0.25 \\
SSM (S4D)             & 4.688 & 2.787 & 11.52 & 34k & 2.1M & 0.40 \\
LSTM                  & 4.676 & 2.787 & 11.46 & 83k & 6.5M & 0.34 \\
GRU                   & 4.639 & 2.787 & 11.37 & 66k & 4.9M & 0.33 \\
MOUNT (adapt.)        & 4.598 & 2.250 & 11.26 & 294k & 20.4M & 0.82 \\
GRU-128-200  & 4.506 & 2.246 & 11.07 & 223k & 39.3M & 1.43 \\
\midrule
\textbf{\ours} & \textbf{4.517} & \textbf{2.237} & \textbf{11.09} & \textbf{122k} & \textbf{2.2M} & \textbf{0.246} \\
\midrule
Large transformer (GRT-style) & 4.413 & 2.203 & 10.75 & 1.34M & 78.2M & 2.11 \\
\bottomrule
\end{tabular}
\end{table}
Table~\ref{tab:main} shows that HeadPoseFormer reduces constant-velocity error by 39.6\% and damped-velocity error by 19.1\% (bootstrap improvement interval $[1.03,1.11]^\circ$). The large transformer lowers error by about $0.10^\circ$ but uses $11\times$ the parameters, $35.5\times$ the MACs and $8.6\times$ the latency. HeadPoseFormer-200 improves error to $4.475^\circ$ at $1.6\times$ latency; GRU-128-200 reaches $4.506^\circ$ at $5.8\times$ latency (Figure~\ref{fig:tradeoff}). 

\subsection{Ablations}
\label{sec:ablation}
Raw quaternions raise HeadPoseFormer-200 error from $4.475^\circ$ to $5.031^\circ$ (+12.4\%), while the corresponding GRU scores $4.635^\circ$ versus $4.630^\circ$. This supports the motion features for the tested transformer, not a universal benefit across encoders.

\begin{figure}[!htb]
\centering
\IfFileExists{figs/fig_horizon.pdf}{\includegraphics[width=0.85\columnwidth]{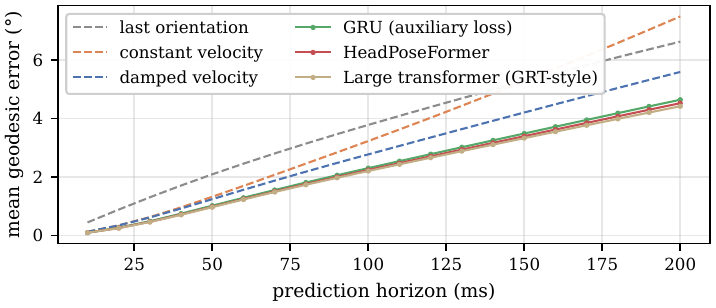}}{\fbox{fig\_horizon.pdf}}
\caption{Mean error versus prediction horizon. Constant velocity overshoots beyond $\approx$150\,ms; the plotted auxiliary-loss learned models remain below
damped velocity across the evaluated horizons.}
\label{fig:horizon}
\end{figure}

With endpoint-only loss, the first 19 outputs remain at the initial prior: all four base sequence models score $2.787^\circ$ at 100\,ms, followed by a jump at 200\,ms. Auxiliary loss lowers the GRU's 100\,ms error to $2.301^\circ$, with nearly unchanged endpoint error ($4.639\to4.635^\circ$). Figure~\ref{fig:horizon} shows the auxiliary-loss models' intermediate-horizon advantage over damped velocity.

Increasing GRU width to 128 gains approximately $0.06^\circ$; extending its context to 200 samples gains another $0.07^\circ$. Longer HeadPoseFormer training improves $4.554\to4.517^\circ$ at unchanged inference cost (Table~\ref{tab:ablation}). Base GRU, LSTM, TCN and SSM endpoint errors differ by less than $0.07^\circ$. HeadPoseFormer also lowers p95 error from damped velocity's $13.95^\circ$ to $11.09^\circ$ (20.5\%). The paired 95\% interval for HeadPoseFormer minus the large transformer is $[0.094,0.115]^\circ$.

\begin{table}[!htb]
\caption{Selected ablations on the common test windows. Error is at 200\,ms; the submitted HeadPoseFormer is in bold. Gains should not be interpreted as multi-seed estimates.}
\label{tab:ablation}
\centering\footnotesize
\setlength{\tabcolsep}{4pt}
\begin{tabular}{lrrr}
\toprule
Configuration & Error ($^\circ$) & Params & ms \\
\midrule
GRU, endpoint loss & 4.639 & 66k & 0.329 \\
GRU, auxiliary loss & 4.635 & 66k & 0.332 \\
GRU-128, auxiliary loss & 4.573 & 223k & 0.769 \\
GRU-128-200 & 4.506 & 223k & 1.430 \\
\ours, initial run & 4.554 & 122k & 0.245 \\
\textbf{\ours, extended training} & \textbf{4.517} & \textbf{122k} & \textbf{0.246} \\
HeadPoseFormer-200 & 4.475 & 157k & 0.403 \\
HeadPoseFormer-200 (raw) & 5.031 & 154k & 0.321 \\
\bottomrule
\end{tabular}
\end{table}
\section{Discussion}
\label{sec:analysis}
The results meet the four goals set in Section~\ref{sec:intro}. For accuracy, HeadPoseFormer lowers damped velocity's $5.58^\circ$ to $4.52^\circ$ on unseen users, and the bootstrap interval excludes zero. For efficiency, it uses 122k parameters, below the 150k target, and 2.2\,M MACs per forecast. For deployability, the single stateless graph ran on the organisers' Qualcomm NPU at 1.2\,ms per window. Invariance holds by construction (Equation~\ref{eq:invariance}), although our ablations do not isolate its effect on error. Overall, HeadPoseFormer reduces the last-orientation predictor's $6.62^\circ$ error by 31.7\%.

\subsection{Accuracy and motion regimes}
\begin{figure}[!htb]
\centering
\IfFileExists{figs/fig_regime.pdf}{\includegraphics[width=0.8\columnwidth]{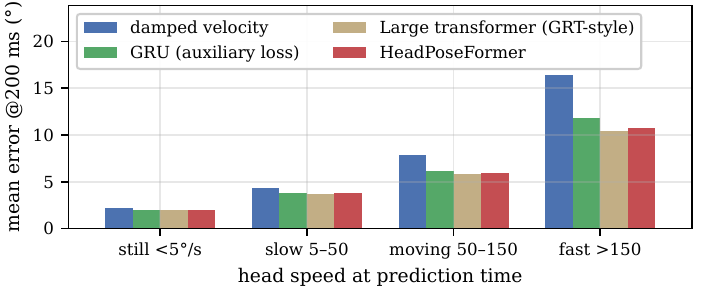}}{\fbox{fig\_regime.pdf}}
\caption{Error at 200\,ms by head speed at prediction time (shares of windows: 1.4\%, 67.5\%, 29.0\%, 2.1\%).}
\label{fig:regime}
\end{figure}

A $20\times$ capacity increase from GRU to the large transformer gains only $0.23^\circ$. HeadPoseFormer improves on damped velocity by 9\%, 14\%, 24\% and 35\% in the still, slow, moving and fast regimes, respectively. Fast-motion error falls from $16.43^\circ$ to $10.71^\circ$ (Figure~\ref{fig:regime}).

Each regime contributes its frequency times its mean error to the global mean. The four groups contribute $0.028^\circ$, $2.539^\circ$, $1.727^\circ$ and $0.223^\circ$, respectively, summing to $4.517^\circ$. Slow windows contribute 56.2\% of the mean, while fast windows contribute 4.9\%.

\begin{figure}[!htb]
\centering
\includegraphics[width=0.8\columnwidth]{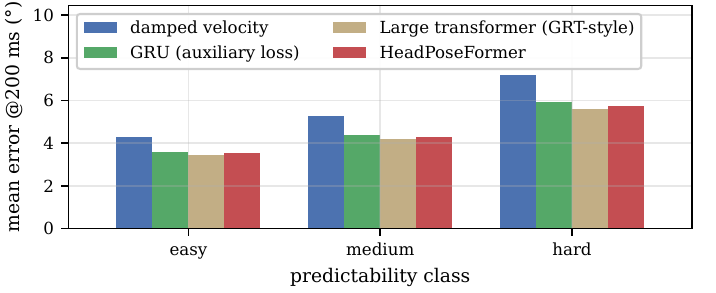}
\caption{Error by recent-trajectory entropy group. \ours\ improves over damped velocity by 17.8\%, 18.7\% and 20.2\% in the easy, medium and hard groups.}
\label{fig:predictability}
\end{figure}

Recent-trajectory entropy terciles~\cite{zhong2025} give HeadPoseFormer errors $3.52^\circ$, $4.29^\circ$ and $5.74^\circ$ versus damped velocity's $4.29^\circ$, $5.27^\circ$ and $7.20^\circ$: improvements persist across predictability groups (Figure~\ref{fig:predictability}). Representation ablations change coupled channels and scaling and do not isolate heading invariance.

\subsection{Deployment trade-offs}\label{sec:tradeoffs}
Accuracy alone does not decide deployment, because latency and size carry 40\% of the challenge score. HeadPoseFormer has $1.83\times$ the base GRU's parameters but 55.3\% fewer MACs and 25.4\% lower desktop latency. Each timing covers one complete stateless forecast.

The official evaluation then tested HeadPoseFormer on target hardware. On the organisers' hidden real-world test set, which lies outside BOXRR-23, HeadPoseFormer scored $4.65^\circ$ ($0.13^\circ$ above our test result) at 1.2\,ms per window on a Qualcomm NPU. It ranked second overall and joint first for innovation with two other teams.

\section{Limitations}
Four limitations qualify these results. Training data contain only Beat Saber sessions; the organisers' hidden test set is outside BOXRR-23. Account-based splits cannot exclude one person holding multiple accounts. We know only the end-to-end NPU time, not how Softmax, LayerNormalization, Erf, reductions and indexing map onto the NPU. A stateful alternative could reduce repeated computation but requires separate accuracy and reset-state checks.

\section{Conclusion}
HeadPoseFormer combines heading-invariant features, motion tokens and residual velocity prediction, reaching $4.52^\circ$ on held-out BOXRR-23 users and $4.65^\circ$ on hidden real-world data at 1.2\,ms on a Qualcomm NPU with 122k parameters. Future work should profile NPU execution and study domain transfer.

\smallskip\noindent Code and model: \url{https://github.com/HeadPoseFormer/HeadPoseFormer}\\
Project page: \url{https://headposeformer.github.io}

\section*{Acknowledgment}
The authors used ChatGPT (OpenAI) and Claude (Anthropic) to assist with drafting and revising portions of the manuscript. The authors reviewed the resulting text and take responsibility for the final manuscript.

{\footnotesize
\let\IJABCbibliography\thebibliography
\renewcommand{\thebibliography}[1]{\IJABCbibliography{#1}\setlength{\itemsep}{1pt}\setlength{\parsep}{0pt}}
\bibliographystyle{unsrt}
\bibliography{references}
}
\end{document}